\documentclass[letterpaper]{article} % DO NOT CHANGE THIS
\usepackage[ccby]{aaai2027}  % DO NOT CHANGE THIS
\usepackage[hyphens]{url}  % DO NOT CHANGE THIS
\usepackage{graphicx} % DO NOT CHANGE THIS
\usepackage{natbib}  % DO NOT CHANGE THIS AND DO NOT ADD ANY OPTIONS TO IT
\usepackage{caption} % DO NOT CHANGE THIS AND DO NOT ADD ANY OPTIONS TO IT
\usepackage{algorithm}
\usepackage{algorithmic}
\usepackage{amsmath}
\usepackage{multirow}
\usepackage{makecell}
\usepackage{colortbl}
\usepackage{appendix}

\usepackage{newfloat}
\usepackage{listings}
\DeclareCaptionStyle{ruled}{labelfont=normalfont,labelsep=colon,strut=off} % DO NOT CHANGE THIS
\floatstyle{ruled}
\newfloat{listing}{tb}{lst}{}
\floatname{listing}{Listing}

\usepackage{booktabs}

\title{FragMCTS: Fragment-Constrained LLM Sampling Guided by MCTS for Multi-Objective Molecule Generation}
\author{
    Hao Tuo\textsuperscript{\rm 1,2},
    Xuanning Hu\textsuperscript{\rm 1,2},
    Xueyan Liu\textsuperscript{\rm 1,2,}\corresponding,
    Bo Yang\textsuperscript{\rm 1,2,}\corresponding
}
\affiliations{

    \textsuperscript{\rm 1}College of Computer Science and Technology, Jilin University, Changchun, China\\
    \textsuperscript{\rm 2}Key Laboratory of Symbolic Computation and Knowledge Engineering of Ministry of Education, Jilin University, Changchun, China\\
    xueyanliu@jlu.edu.cn, ybo@jlu.edu.cn

}

\begin{document}

\maketitle

\begin{abstract}
Multi-objective molecule generation aims to design molecules that simultaneously satisfy multiple properties, which has garnered significant attention due to its potential for improving therapeutic efficacy, safety, and resistance mitigation. 
For this task, fragment-based methods offer chemically meaningful and interpretable generation units. However, existing approaches typically rely on predefined fragment libraries and rule-based assembly templates, restricting exploration to a closed fragment space. 
Accordingly, we propose FragMCTS, a fragment-based multi-objective molecule generation framework that couples Pareto-aware Monte Carlo Tree Search (MCTS) with LLM-based molecular sampling. 
By using LLMs as open-ended fragment-conditioned molecular samplers, FragMCTS introduces new fragments from generated molecules to progressively expand the fragment library during search, while Pareto-aware MCTS uses multi-objective feedback to guide generation toward promising subspaces. Together, these components form a closed loop of subspace selection, molecular sampling, evaluation, and fragment-space expansion, enabling progressive and goal-directed exploration beyond the initial fragment space. 
Experiments on challenging dual-target and multi-property benchmarks show that FragMCTS achieves state-of-the-art multi-objective solution quality and effectively expands the explored fragment space. Further structural analyses suggest that the constrained fragments participate in predicted protein-ligand interactions, providing interpretable fragment-level guidance for molecular design.
\end{abstract}

\begin{links}
    \link{Code}{https://github.com/TH1052638958/FragMCTS}
    %\link{Extened version}{https://arxiv.org/abs/2511.14559}
\end{links}

\section{Introduction}
Molecule generation for drug design is inherently a multi-objective optimization problem. A promising candidate is expected to satisfy multiple pharmacological requirements simultaneously~\cite{DD1,DD2}, including target potency, selectivity, drug-likeness, synthetic accessibility, and favorable ADMET profiles. These objectives are often conflicting, which makes drug design inherently a process of balancing trade-offs across multiple criteria.

Deep generative models have enabled a variety of computational strategies for molecule generation.
These strategies operate at different structural granularities. Many fine-grained methods generate molecules at the token or atom level~\cite{PMMG, REINVENT, ParetoDrug}, while fragment-based approaches use larger molecular substructures as generation units.
The former typically involves long sequences of local decisions. In such sequential generation, early suboptimal choices may constrain subsequent steps and affect the quality of final molecules~\cite{JTVAE, CIDD}. 
The latter~\cite{AIxFuse, CombiMOTS} provides a more chemically meaningful alternative by using molecular fragments, such as functional groups or pharmacophoric motifs, as generation units. This design better aligns with medicinal chemistry, where many molecular properties and protein-ligand interactions are strongly influenced by key fragments. By using fragments as building blocks, these methods can improve chemical interpretability and reduce the number of fine-grained decisions required to construct complete molecules. 

However, existing fragment-based methods are often built on predefined fragment libraries and rule-based assembly templates. While this design improves controllability and chemical validity, it also restricts exploration to a closed fragment space, making the search highly dependent on the coverage of the initial fragment library. This limitation is particularly problematic for multi-objective molecule generation, where high-quality trade-off solutions may lie in diverse regions of chemical space. Restricting generation to a predefined fragment space may therefore limit the attainable Pareto front and exclude promising trade-offs that require structural motifs absent from the predefined library.

Benefiting from large-scale pretraining on chemical and textual data, Large Language Models (LLMs) can encode broad chemical priors for generating chemically plausible molecules, and have been increasingly applied to drug discovery tasks~\cite{LLM}. 
Their instruction-following capability provides a potential mechanism for fragment-constrained generation: given a set of required fragments, LLMs can generate complete molecules containing these fragments while introducing additional structural motifs.
Importantly, this process is not merely fragment concatenation or linker design.
This capability suggests that LLMs can serve as open-ended samplers for fragment-constrained chemical subspaces rather than simply assembling predefined building blocks. This open-ended constrained sampling provides a potential mechanism for expanding molecular exploration beyond fixed fragment libraries.

However, open-ended fragment-conditioned sampling by LLMs does not automatically lead to goal-directed optimization. Although LLMs can generate valid molecules under fragment constraints, this sampling capability alone does not determine which subspaces are promising for multi-objective optimization.
Therefore, the key challenge is how to guide such open-ended fragment-conditioned sampling toward promising regions under multiple objectives. 

To address this challenge, we propose FragMCTS, a fragment-based framework that couples Pareto-aware Monte Carlo Tree Search (MCTS) with LLM-based molecular sampling for multi-objective molecule generation. 
Pareto-aware MCTS selects promising fragment-constrained subspaces according to multi-objective feedback, while the LLM generates complete molecules conditioned on the selected fragments. The generated molecules are evaluated and decomposed to expand the fragment library, forming a closed loop that enables goal-directed exploration beyond fixed fragment spaces.
Our key contributions are summarized as follows:
\begin{itemize}
    \item We employ LLMs as fragment-constrained chemical subspace samplers and dynamically expand the fragment library to enable open-ended chemical space exploration.
 
    \item We introduce Pareto-aware MCTS to provide goal-directed guidance for LLM-based molecular sampling, enabling FragMCTS to identify promising fragment-constrained subspaces under multiple objectives. 
    \item Experiments demonstrate that FragMCTS achieves state-of-the-art performance, while visualization analyses show that preserved key fragments participate in important protein--ligand interactions, providing interpretable fragment-level guidance for molecular design. 
\end{itemize}

\section{Related Works}

\subsection{Multi-objective Molecule Generation}
With the development of AI-driven drug design, molecule generation has increasingly been formulated as a multi-objective optimization task, aiming to jointly optimize potency, safety, and pharmacokinetic properties. Early methods such as JT-VAE~\cite{JTVAE} optimize molecules in continuous latent spaces, but the search process lacks explicit chemical interpretability. REINVENT~\cite{REINVENT} formulates SMILES generation as a reinforcement learning problem, yet typically combines multiple objectives into a scalar reward, which may obscure trade-offs among competing properties. Recent methods, including PMMG~\cite{PMMG} and ParetoDrug~\cite{ParetoDrug}, introduce Pareto-aware mechanisms to better preserve multi-objective trade-offs. However, these methods mainly operate at the atom level, where long generation trajectories and chemically unstable intermediates may lead to error accumulation and limit the quality of generated molecules.
\subsection{Fragment-based Molecule Generation}
Fragment-based molecule generation provides more interpretable and chemically meaningful design units by treating functional groups or pharmacophoric motifs as building blocks. TransPharmer~\cite{Transpharmer} represents molecules as pharmacophore graphs and applies a GPT-based generative model, while DiffLinker~\cite{DiffLinker} uses diffusion models to connect given molecular fragments. These methods are effective for motif-conditioned generation or fragment linking, but are not designed for multi-objective optimization. Other approaches combine fragment assembly with search or learning strategies. AIxFuse~\cite{AIxFuse} integrates active learning and reinforcement learning with predefined growth anchors, and CombiMOTS~\cite{CombiMOTS} uses tree search with reaction templates for synthesis-aware assembly. Although these frameworks improve controllability and chemical feasibility, they largely rely on static fragment libraries and predefined assembly rules, restricting exploration to a closed fragment space.

\subsection{Large Language Models for Molecule Generation}
LLMs have recently attracted attention in molecular design due to their broad chemical priors and instruction-following capabilities. LMLF~\cite{LMLF} iteratively refines molecules toward improved binding affinity, CIDD uses reflection-based feedback to revise candidates, ELILLM~\cite{hu} searches in the embedding space of LLMs, and K-BTS~\cite{K-BTS} closes the drug discovery loop through an LLM-based bi-level Thompson sampling framework. These methods demonstrate the potential of LLMs for molecular optimization, but mainly focus on single-objective settings. MOLLEO~\cite{MOLLEO} further incorporates LLMs into genetic algorithms as chemistry-aware crossover and mutation operators, using target property names and scores as prompts. However, such prompt-level guidance provides only implicit optimization signals, especially for novel target-related tasks where property names or numerical scores may not fully convey biological constraints.
In this work, FragMCTS uses Pareto-aware MCTS to provide explicit optimization guidance for LLM-based molecular sampling. Instead of relying on prompt-level signals alone, FragMCTS leverages multi-objective feedback to direct the LLM toward promising fragment-constrained subspaces.

\section{Method}
We propose FragMCTS, a fragment-based framework for multi-objective molecule generation. As illustrated in Figure~\ref{Construct Search Tree}, FragMCTS formulates molecule generation as a search process over fragment-constrained chemical subspaces. Figure~\ref{Fig PMCTS} presents the overall workflow, which integrates Pareto-aware tree search with LLM-based molecular sampling. The following sections describe the construction of the search tree and the detailed generation process.
\subsection{Fragment-Based Chemical Space Search Tree}
\begin{figure}
    \centering
    \includegraphics[width=1.0\linewidth]{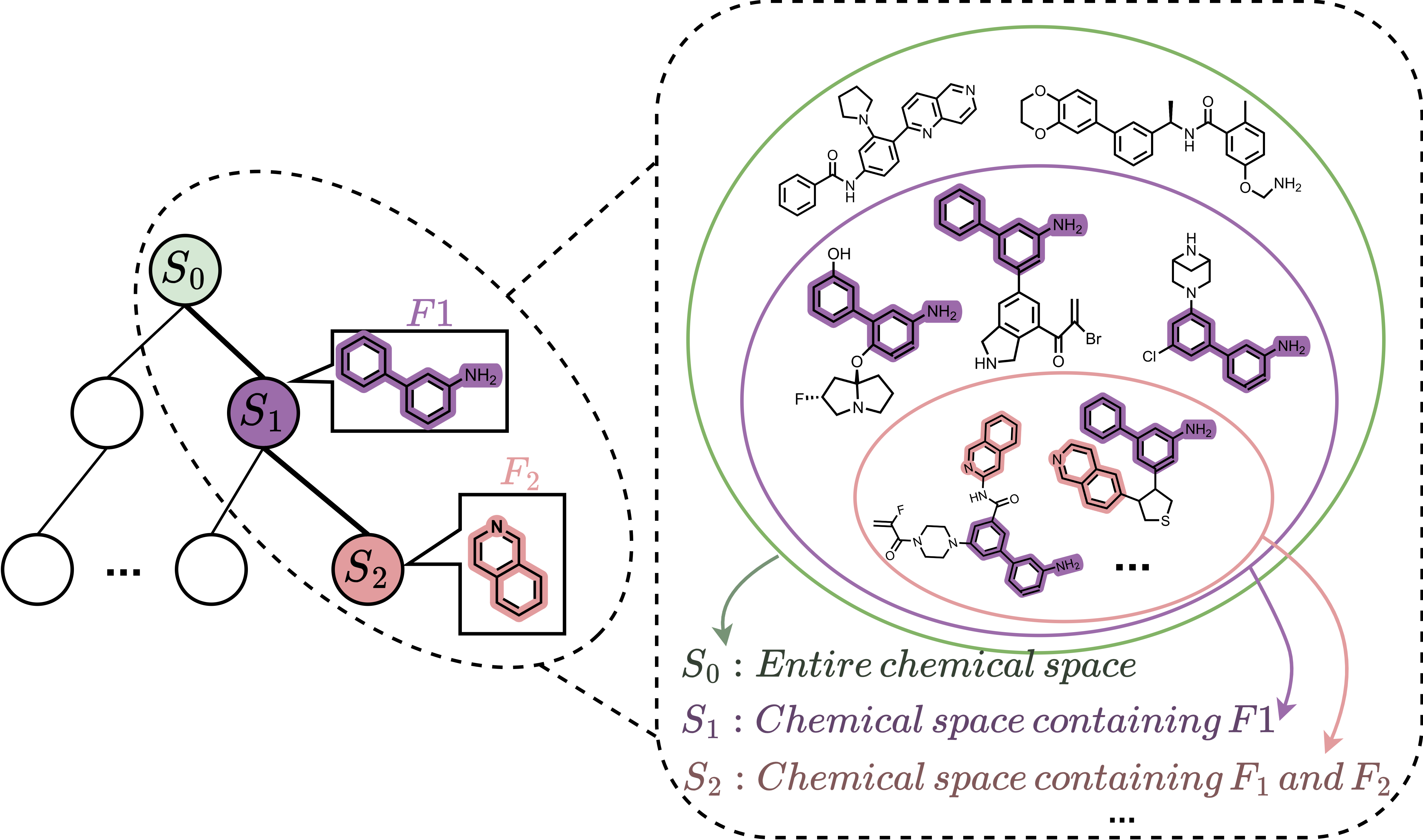}
    \caption{Fragment-Based Chemical Space Search Tree. The root node $S_0$ represents the unconstrained global chemical space. Each branch adds a fragment constraint to the current node, thereby defining a more specific chemical subspace.}
    \label{Construct Search Tree}
\end{figure}
As shown in Figure \ref{Construct Search Tree}, unlike atom-level generation methods, where each node usually corresponds to a partial molecule, each node in our search tree represents an implicit chemical subspace defined by a set of accumulated fragment constraints, which allows FragMCTS to search over chemically meaningful regions. Let $\mathcal{X}$ denote the global chemical space, and each fragment ${F}_{i}$ defines a structural constraint on generated molecules. We define an indicator function $\phi(m,F)$ to determine whether molecule $m$ contains fragment $F$:
\begin{equation}
\phi(m,F)= \begin{cases}
1, & \text{if molecule } m \text{ contains fragment } F,\\
0, & \text{otherwise}. 
\end{cases} 
\end{equation}

For a tree node $s$, we denote by $\mathcal{C}(s)$ the set of fragment constraints accumulated along the path from the root to $s$. The chemical subspace represented by node $s$ is defined as 
$
\Omega(s)=\{m\in\mathcal{X}\mid \phi(m,F)=1,\ \forall F\in\mathcal{C}(s)\}. 
$
Therefore, $\Omega(s)$ contains all molecules that satisfy the fragment constraints associated with node $s$. The root node $s_0$ represents the unconstrained chemical space, where 
$
\mathcal{C}(s_0)=\emptyset$ and $ \Omega(s_0)=\mathcal{X}
$.
Starting from the root, the search tree is expanded by adding new fragment constraints. Specifically, given a node $s$ and a candidate fragment ${F}_{i}$, a child node $s'$ is created by updating the constraint set as  
$
\mathcal{C}(s')=\mathcal{C}(s)\cup\{{F}_{i}\}. 
$
Accordingly, the child node corresponds to a more specific chemical subspace: 
$
\Omega(s')\subseteq \Omega(s).
$
Thus, a path from the root to a node($s_0$ to $s_k$) defines a sequence of increasingly constrained chemical subspaces: 
$
\mathcal{X}=\Omega(s_0)\supseteq \Omega(s_1)\supseteq \cdots \supseteq \Omega(s_k). 
$
Each fragment narrows the accessible chemical space and guides generation toward molecules containing more specific structural motifs. 

\subsection{Pareto Monte Carlo Tree Search Based on LLMs}
\begin{figure*}[t]
    \centering
    \includegraphics[width=1\linewidth]{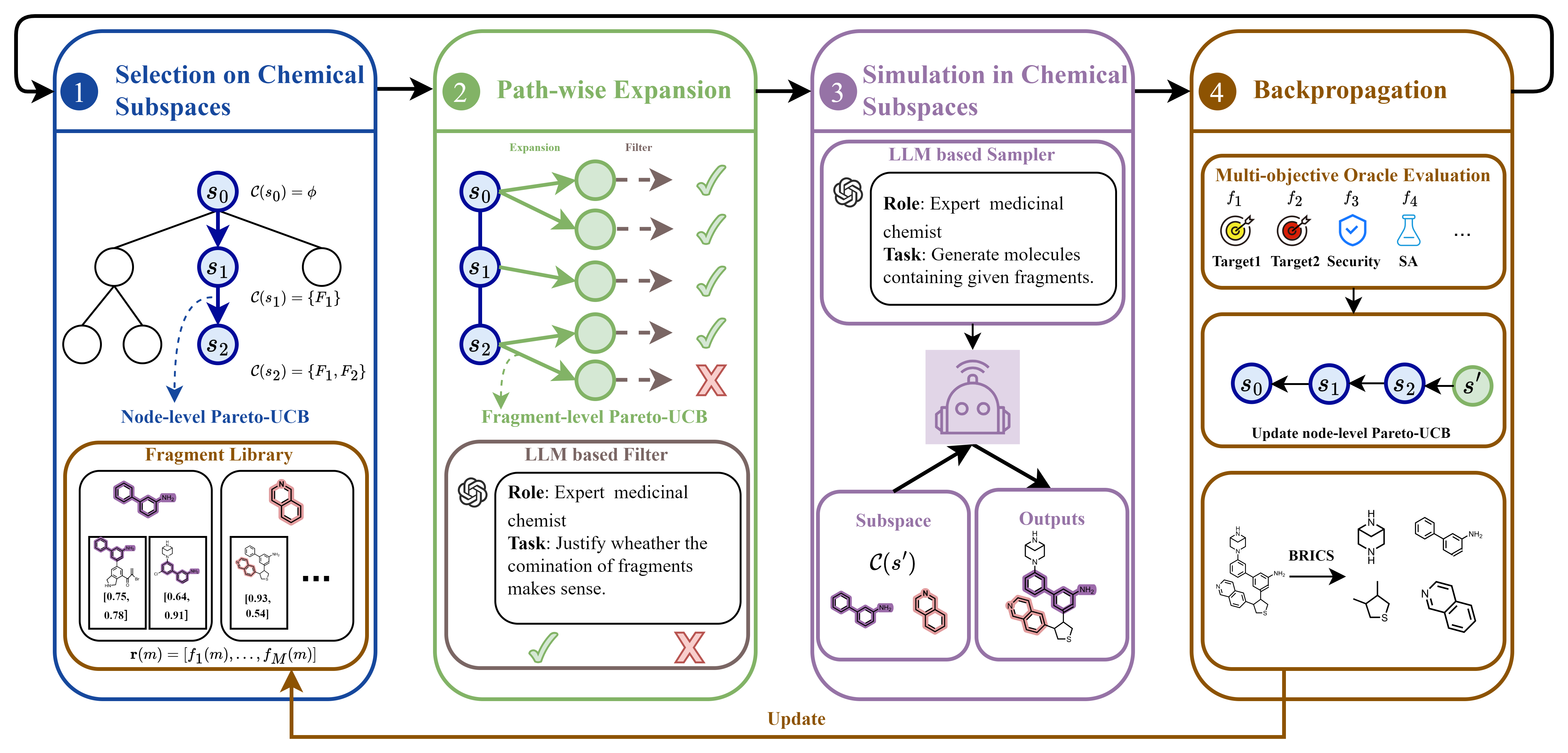}
    \caption{Overview of the FragMCTS Framework. FragMCTS follows a four-stage iterative cycle over fragment-constrained chemical subspaces. During \textbf{Selection}, non-dominated child nodes are selected by node-level Pareto-UCB. In \textbf{Expansion}, candidate fragments are chosen by fragment-level Pareto-UCB from the fragment library, which records fragments, associated molecules, and oracle-evaluated reward vectors, and filtered by the LLM for compatibility with the current subspace to create feasible child nodes for the nodes in the selection path. During \textbf{Simulation}, the LLM samples complete molecules satisfying the selected fragment constraints. Finally, in \textbf{Backpropagation}, generated molecules are evaluated by oracles and the rewards are used to update the node-level Pareto-UCB, and generated molecules are decomposed to update the fragment library and fragment-level Pareto-UCB, forming a closed loop that guides the search toward the Pareto front. }
    \label{Fig PMCTS}
\end{figure*}
Based on the fragment-based chemical space search tree, FragMCTS employs a Pareto-aware Monte Carlo Tree Search algorithm to identify promising fragment-constrained subspaces under multiple objectives as shown in Figure \ref{Fig PMCTS}. Given $M$ objectives, each generated molecule $m$ is evaluated by external property oracles and assigned a reward vector: 
$
\mathbf{r}(m)=[f_1(m), f_2(m), \ldots, f_M(m)], 
$
where $f_j(m)$ denotes the value of the $j$-th objective. The goal is to generate a set of molecules that approximates the Pareto front.
Each MCTS iteration consists of four stages: selection, path-wise expansion, simulation, and backpropagation. 
\subsubsection{Selection} Starting from the root node $s_0$, FragMCTS recursively selects child nodes according to a Pareto-aware Upper Confidence Bound(UCB). For a child node $s'$ of node $s$, we define the node-level UCB vector as 
\begin{equation}
\mathbf{U}(s')= \frac{1}{|\mathcal{A}(s')|}\sum_{m \in \mathcal{A}(s')}{\mathbf{r}(m)}+ \lambda \sqrt{\frac{\log(N(s))}{N(s')}}\mathbf{1}, 
\end{equation} 
where $\mathcal{A}(s')$ stores molecules sampled from the subspace $\Omega(s')$, $\lambda$ is the exploration coefficient, $N(s)$ represents the visiting count of $s$ and $\mathbf{1}$ is an all-one vector. The first term favors subspaces that have historically generated high-quality molecules, while the second term encourages exploration of less visited subspaces. Instead of scalarizing multiple objectives into a single reward during selection, we identify the non-dominated child nodes according to their UCB vectors and randomly select one of them for traversal. This process is repeated until a path from the root is obtained.
% where $\mathcal{P}$ denotes the selected path and $s_L$ is the deepest selected node. 
\subsubsection{Path-Wise Expansion} 

In the fragment-constrained search tree, each node represents a chemical subspace, while the fragment library is dynamically updated during search. Therefore, expanding only the selected leaf node, as in conventional MCTS, may limit exploration: newly discovered fragments can only be incorporated into the deepest subspace, leaving broader ancestor subspaces constrained by earlier fragment choices.  
To overcome this limitation, FragMCTS expands every node along the selected path using the current fragment library $\mathcal{F}^{(t)}$ and generated molecule set $\mathcal{D}^{(t)}$. At initialization, a set of valid molecules is randomly sampled to form $D^{(0)}$. These molecules are evaluated and decomposed to construct the initial fragment library $\mathcal{F}^{(0)}$. For each fragment $F\in\mathcal{F}^{(t)}$, we define the fragment-level UCB vector as
\begin{equation}
\mathbf{U}(F)= \frac{1}{|\mathcal{M}(F)|}\sum\limits_{m \in \mathcal{M}(F)}{\mathbf{r}(m)}+ \lambda \sqrt{\frac{\log({|\mathcal{D}^{(t)}}|)}{|\mathcal{M}(F)|}}\mathbf{1}, 
\end{equation} 
where $\mathcal{M}(F)=\{m\in \mathcal{D}^{(t)}| \phi(m,F)=1\}$ stores generated molecules containing fragment $F$. For node $s_i \in \mathcal{P}$, we identify the non-dominated fragments to form the candidate set $\mathcal{G}^{(t)}(s_{i})$. However, path-wise expansion may introduce many chemically implausible subspaces, because not every fragment can be reasonably combined with the accumulated constraints of a node. Therefore, FragMCTS further uses the LLM as a feasibility filter. Given the current constraint set $\mathcal{C}(s_i)$, the LLM identifies fragments that can be plausibly incorporated into molecules satisfying the current constraints:
\begin{equation}
    \mathcal{G}_{filtered}^{(t)}(s_{i})=LLM(Prompt(\mathcal{G}^{(t)}(s_{i})|\mathcal{C}(s_i))).
\end{equation}
For each filtered fragment $F \in \mathcal{G}_{filtered}^{(t)}(s_i)$, FragMCTS creates a new child node $s'$ by updating the constraint set:
$
    \mathcal{C}(s')=\mathcal{C}(s_i)\cup\{F\}
$.
The new node $s'$ therefore represents a more constrained chemical subspace $\Omega(s')\subseteq\Omega(s_i)$.

\subsubsection{Simulation} After expansion, each newly created node $s'$ represents an implicit fragment-constrained chemical subspace $\Omega(s')$. Since this subspace cannot be enumerated directly, FragMCTS uses the LLM as a molecular sampler. Specifically, the accumulated fragment constraints $\mathcal{C}(s')$ are converted into a prompt, and the LLM generates a set of complete molecules conditioned on these constraints:
\begin{equation} 
\mathcal{D}(s') \sim \mathrm{LLM}(\mathrm{Prompt}(\mathcal{C}(s'))), 
\end{equation} 
where $\mathcal{D}(s')$ denotes the molecules sampled from node $s'$. In this stage, the LLM is not required to understand the detailed optimization objectives or infer target-specific design directions. Its role is constrained molecular sampling: generating chemically valid molecules that contain the specified fragments. The multi-objective optimization signal is provided by external oracles after generation. 

\subsubsection{Backpropagation} For each evaluated molecule $m$, its reward vector $\mathbf{r}(m)$ is propagated back to the nodes associated with its generation path. For every ancestor node $s$ on the corresponding path, FragMCTS updates the visit count and molecule archive:  
$
N(s)\leftarrow N(s)+1
$
, 
$
\mathcal{A}(s)\leftarrow \mathcal{A}(s)\cup\{m\}
$.

This update allows subsequent selection steps to favor fragment-constrained subspaces that consistently produce molecules with strong Pareto trade-offs. In addition to updating tree statistics, FragMCTS further expands the fragment library. Each valid generated molecule is decomposed into fragments $\mathcal{B}(m)$ using BRICS~\cite{BRICS}, which cleaves synthetically accessible bonds. 
% \begin{equation} 
% \mathcal{B}(m)=\mathrm{BRICS}(m), 
% \end{equation} 
%where $\mathcal{B}(m)$ denotes the set of fragments extracted from molecule $m$.
Newly discovered fragments are added to the evolving fragment library: 
\begin{equation} 
\mathcal{F}^{(t+1)}= \mathcal{F}^{(t)} \cup \mathcal{B}(m). 
\end{equation}
The UCB vector of nodes $\mathbf{U}(s)$ and fragments $\mathbf{U}(F)$ are then updated according to the occurrence and reward statistics of fragments discovered during the search. As a result, fragments extracted from high-quality molecules are more likely to guide future expansion. Through this process,  Pareto-aware MCTS provides explicit search guidance over fragment-constrained chemical subspaces, while the LLM performs constrained molecular sampling within selected subspaces. The generated molecules are evaluated and decomposed to enrich the fragment library, forming a closed loop of subspace selection, molecular sampling, oracle evaluation, and fragment-space expansion, enabling goal-directed exploration beyond fixed fragment libraries.
\section{Experiments}
To validate the effectiveness of FragMCTS, we conduct comprehensive experiments from three aspects. We first perform detailed comparisons with existing methods using quantitative metrics to assess the overall multi-objective optimization performance. We then conduct ablation studies to verify the necessity of each key component in FragMCTS. Finally, through a representative case study, we demonstrate the ability of FragMCTS to provide interpretable guidance for molecular design and highlight its potential for practical drug discovery applications.
\subsection{Experimental Settings}
\subsubsection{Benchmarks}
Since binding affinity to target proteins is the primary objective in drug design, we evaluate FragMCTS on two widely used dual-target benchmarks: \textbf{GSK3$\boldsymbol{\beta}$-JNK3}~~\cite{GSK1,GSK2} are pivotal targets in the treatment of neurodegenerative diseases, such as Alzheimer’s disease, where dual-target inhibition has been proposed to provide superior therapeutic outcomes compared to single-target therapies. \textbf{DHODH-ROR$\boldsymbol{\gamma}$t}~\cite{DHODH1,DHODH2} are key targets in immune-mediated inflammatory diseases, and their simultaneous inhibition has been investigated for autoimmune disorder treatment.

Beyond target affinity, candidates must also satisfy multiple pharmacological requirements. Following PMMG~\cite{PMMG}, we further extend the dual-target benchmarks by incorporating five drug-likeness-related objectives: \textbf{Permeability}, which reflects the ability of molecules to cross biological membranes; \textbf{Metabolic Stability}, which measures resistance to enzymatic degradation; \textbf{Toxicity}, which evaluates potential toxicological liabilities; \textbf{QED}, which quantifies drug-likeness based on multiple molecular descriptors; and \textbf{SA}, which estimates synthetic accessibility.

For target-specific binding affinity, we use smina~\cite{smina} to compute docking scores. QED and SA are calculated using RDKit. Following the protocols of ChemTS~\cite{properties} and PMMG~\cite{PMMG}, we use pre-trained predictors to evaluate Permeability, Metabolic Stability, and Toxicity trained on datasets curated from ChEMBL and the Therapeutics Data Commons (TDC). To make different objectives comparable, all raw scores are normalized to $[0,1]$ using Gaussian modifiers.

\subsubsection{Baselines}
We evaluate FragMCTS against seven SOTA multi-objective molecule generation baselines, spanning latent-space optimization: \textbf{JTVAE}~\cite{JTVAE}; atom-by-atom growth: \textbf{MARS}~\cite{MARS}, \textbf{REINVENT}~\cite{REINVENT}, \textbf{PMMG}~\cite{PMMG}, \textbf{ParetoDrug}~\cite{ParetoDrug}; fragment-based combinatorial frameworks: \textbf{CombiMOTS}~\cite{CombiMOTS}, \textbf{AIxFuse}~\cite{AIxFuse}.
% \textbf{JTVAE}~\cite{JTVAE} maps discrete molecule structures into a continuous latent space and performs the heuristic search for optimization.
% \textbf{MARS}~\cite{MARS} treats generation as a Markov Chain Monte Carlo (MCMC) sampling process characterized by iterative graph edits.
% \textbf{REINVENT}~\cite{REINVENT}, a sequence-based reinforcement learning framework, utilizes recurrent neural networks to generate SMILES strings.
% \textbf{PMMG} (2025)~\cite{PMMG} and \textbf{ParetoDrug} (2024)~\cite{ParetoDrug} model the assembly process as an atom-by-atom growth strategy.
% \textbf{CombiMOTS} (2025)~\cite{CombiMOTS} and \textbf{AIxFuse} (2024)~\cite{AIxFuse} are fragment-based combinatorial frameworks, which design molecules through rule-based connections of pre-defined building blocks.

\subsubsection{Evaluation metrics}

All evaluated methods were standardized to generate 10,000 molecules. The implementation details are provided in the Appendix.
To rigorously quantify the quality and chemical validity of the generated molecules, we utilize two primary evaluation metrics. \textbf{Hypervolume (HV)}: This metric measures the volume of the objective space covered by the non-dominated set, serving as a comprehensive indicator of both convergence and the spread of the solutions. $\mathbf{R_2}$\textbf{-distance}: This measures the distance from the objective vectors of generated molecules to the origin. In our maximization framework, this distance serves as a proxy for the overall average quality of the results, where higher values reflect the ability of the model to generate molecules that maximize multiple objectives simultaneously.

\begin{table*}
    \centering
  
  \label{result table}
    \begin{tabular}{cccc|cc}
    \toprule
\multirow{2}{*}{Task}&\multirow{2}{*}{Method}&\multicolumn{2}{c|}{GSK3$\beta$-JNK3}&\multicolumn{2}{c}{DHODH-ROR$\gamma$t}\\
{}&{}&HV$\uparrow$&$R_2$-Dis$\uparrow$&HV$\uparrow$&$R_2$-Dis$\uparrow$\\
\midrule
\multirow{8}{*}{Dual-target}&JTVAE&0.2886$\pm$0.0061&0.1395$\pm$0.0025&0.1837$\pm$ 0.0091&0.0817$\pm$0.0027 \\
{}&MARS&0.2076$\pm$0.0044&0.1732$\pm$0.0014&0.3131$\pm$0.0093&0.2314$\pm$0.0015\\
{}&REINVENT&\underline{0.8427$\pm$0.0052}&0.2096$\pm$0.0012&0.7269$\pm$0.0086&0.3921$\pm$0.0017\\
{}&PMMG(2025)&0.3533$\pm$0.0039&0.1568$\pm$0.0019&0.1923$\pm$0.0066&0.0957$\pm$0.0051\\
{}&ParetoDrug(2024)&0.1975$\pm$0.0053&0.1568$\pm$0.0022&0.6471$\pm$0.0093&\underline{0.4112$\pm$0.0037}\\
{}&CombiMOTS(2025)&0.4571$\pm$0.0025&0.1634$\pm$0.0017&0.7248$\pm$0.0059&0.3159$\pm$0.0024\\
{}&AIxFuse(2024)&0.7173$\pm$0.0048&\underline{0.2419$\pm$0.0019}&\underline{0.7834$\pm$0.0078}&0.3972$\pm$0.0033\\
\rowcolor{gray!40}
{}&FragMCTS&\textbf{0.9118$\pm$0.0069}&\textbf{0.2658$\pm$0.0014}&\textbf{0.8087$\pm$0.0052}&\textbf{0.4245$\pm$0.0051}\\
\midrule
\multirow{9}{*}{\makecell{Dual-target\\ Multi-property}}
&JTVAE&0.0621$\pm$0.0012&0.9921$\pm$0.0092&0.0196$\pm$0.0017&1.0523$\pm$0.0078\\
{}&MARS&0.0719$\pm$0.0025&0.9122$\pm$0.0072&0.0692$\pm$0.0021&1.1405$\pm$0.0094\\
{}&REINVENT&0.0795$\pm$0.0105&0.8927$\pm$0.0093&0.1537$\pm$0.0075&0.2459$\pm$0.0071\\
{}&PMMG(2025)&0.0081$\pm$0.0075&0.9872$\pm$0.0121&0.0049$\pm$0.0027&1.0154$\pm$0.0082\\
{}&ParetoDrug(2024)&0.0042$\pm$0.0021&0.7541$\pm$0.0085&0.0721$\pm$0.0035&1.0254$\pm$0.0071\\
{}&CombiMOTS(2025)&0.0874$\pm$0.0041&0.9821$\pm$0.0075&0.0948$\pm$0.0059&1.1241$\pm$0.0084\\
{}&AIxFuse(2024)&0.0844$\pm$0.0051&0.8769$\pm$0.0094&0.1428$\pm$0.0035&0.9874$\pm$0.0059\\
\rowcolor{gray!40}
{}&FragMCTS-DT&\underline{0.1294$\pm$0.0031}&\underline{1.0652$\pm$0.0051}&\underline{0.1742$\pm$0.0041}&\underline{1.2105$\pm$0.0084}\\
\rowcolor{gray!40}
{}&FragMCTS&\textbf{0.2471$\pm$0.0059}&\textbf{1.2835$\pm$0.0079}&\textbf{0.2812$\pm$0.0025}&\textbf{1.3627$\pm$0.0074}\\
\bottomrule
    \end{tabular}
\caption{Performance comparison across different target pairs and baselines from 3 runs.}
\end{table*}
\subsection{Main Results}
\subsubsection{Performance on multi-objective trade-off}
As illustrated in Table \ref{result table}, FragMCTS achieves the highest HV, indicating a better overall trade-off between solution quality and coverage in the objective space. %demonstrating that the generated non-dominated solutions converge most closely to the theoretical Pareto frontier. 
And the highest average $R_2$-distance further validates the overall high quality of the resulting solution set. 
Notably, we further evaluated the molecules generated by FragMCTS under the dual-target-only setting on the remaining pharmacological properties, denoted as FragMCTS-DT. Although FragMCTS-DT was optimized solely for target affinity and did not explicitly incorporate general pharmacological property constraints during generation, it still outperformed most baselines, achieving the second-best results across the board. This phenomenon can be attributed to the domain knowledge of the drug-like chemical space within the LLM. By leveraging these learned priors, the model naturally biases its generation toward candidates with favorable drug-likeness, enabling the production of high-quality solutions even when guided only by target-specific objectives.
\subsubsection{Reference Pareto Front}

To further analyze the quality of Pareto fronts, we quantify the number of solutions identified by each method on two types of Pareto fronts: the within-method Pareto front and the reference Pareto front. The within-method Pareto front consists of non-dominated solutions within the generated set of each individual method. In contrast, the reference Pareto front is constructed by extracting non-dominated solutions from the aggregated pool of generated molecules across all evaluated methods. Since the true Pareto front of the underlying chemical space is unknown, this reference front serves as an empirical approximation that enables cross-method comparison and provides a stronger benchmark than any single within-method front.

\begin{figure}
    
    \includegraphics[width=1.0\linewidth]{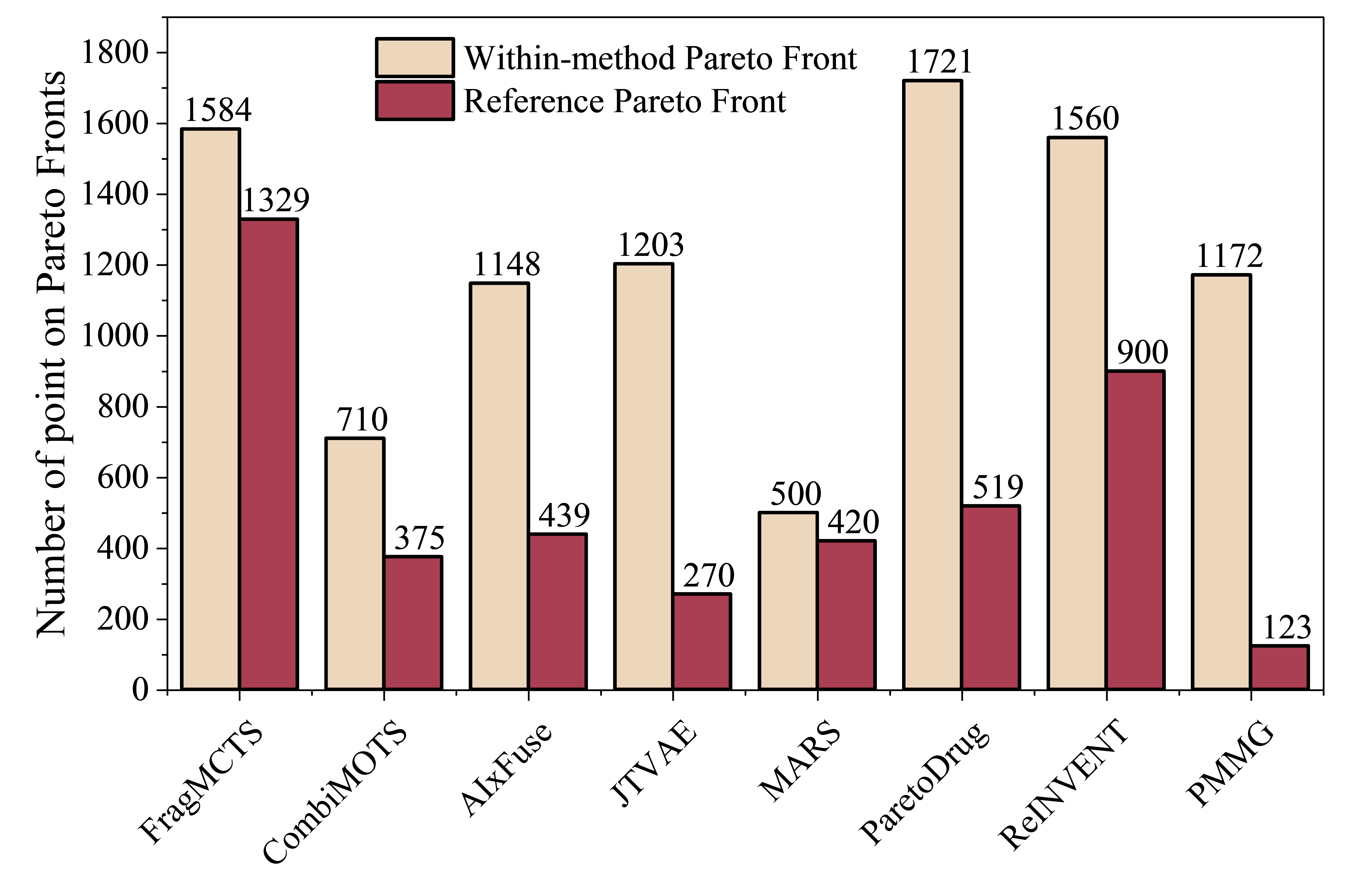}
    \caption{Number of points located in the Pareto Front.}
    \label{FP}
\end{figure}

As shown in Figure \ref{FP}, all methods generate many molecules on their respective within-method Pareto fronts, indicating their ability to identify diverse trade-off solutions. %demonstrating an inherent capacity for multi-objective trade-offs. 
However, a precipitous decline in the number of solutions of baseline methods when evaluating from their within-method Pareto front to the reference Pareto front. This indicates that these methods are confined to the sub-optimal regions of the chemical space, making redundant exploration on within-method Pareto fronts.
While FragMCTS identifies the highest number of solutions on the reference Pareto front, demonstrating its stronger ability to explore promising regions of the chemical space and identify competitive trade-off solutions. %demonstrating its superior ability to escape local optima and perform a vast amount of meaningful exploration. 
More importantly, 84\% (1329/1584) points located on the within-method Pareto front are also retained on the reference Pareto front. The high overlap suggests that FragMCTS does not merely produce solutions that are locally non-dominated within its own generated set, but discovers trade-off solutions that remain competitive under cross-method comparison. This indicates that FragMCTS provides a closer empirical approximation to the true Pareto front. 
\subsubsection{Analysis of Fragment-Constrained Sampling}
To further examine whether FragMCTS truly performs fragment-constrained chemical subspace sampling, we compare it with AIxFuse and CombiMOTS using three fragment-level metrics. The first metric is the \textbf{Constraint Satisfaction Rate(CSR)}, which measures the proportion of generated molecules that contain the given constraint fragments. We further define the \textbf{Soft CSR}, which measures the proportion of generated molecules that retain at least half of the structural information of the constraint fragments. The third metric is the \textbf{New-Fragment Introduction Rate(NFIR)}, which measures the proportion of generated molecules that contain additional fragments beyond the given constraints.

As shown in Table~\ref{tab:fragment_analysis}, AIxFuse and CombiMOTS achieve a constraint satisfaction rate of 100\%, since they rely on rule-based fragment assembly or template-based recombination, where the input fragments are explicitly preserved during molecule construction. FragMCTS achieves a CSR of 87.6\%, indicating that the LLM can satisfy most fragment constraints without relying on hard-coded assembly rules. Its Soft CSR further reaches 100\%, showing that the non-strictly matched molecules still retain substantial structural information from the given fragments. This soft constraint-following behavior enables FragMCTS to explore fragment-related variants rather than being restricted to exact fragment matches, thereby improving robustness and expanding the accessible chemical space.

% More importantly, FragMCTS shows a substantially higher ability to introduce new fragments. The new-fragment introduction rate of FragMCTS reaches 94.1\%, whereas AIxFuse and CombiMOTS both obtain 0\%. This is because rule-based fragment assembly methods operate within a closed fragment space: generated molecules are constructed by recombining predefined fragments and therefore cannot autonomously introduce novel structural motifs beyond the input fragment library. In contrast, FragMCTS uses the LLM to generate complete molecules under fragment constraints. The high new-fragment introduction rate indicates that the LLM does not simply concatenate the given fragments; instead, it samples molecules from the corresponding fragment-constrained chemical subspace, where additional structural motifs can naturally emerge. These motifs can be further decomposed and added to the evolving fragment library, enabling FragMCTS to progressively expand the searchable chemical space beyond the initial fragment set.
More importantly, FragMCTS shows a substantially higher ability to introduce new fragments. Its NFIR reaches 94.1\%, whereas AIxFuse and CombiMOTS both obtain 0\%. A nonzero NFIR indicates structural exploration beyond the conditioning fragments. We further compared fragments extracted from generated Pareto-front molecules against Enamine’s catalog of approximately 2.86 million building blocks. Of these fragments, 42.75\% were absent, supporting the discovery of promising structures beyond this extensive collection. In contrast, the baselines’ zero NFIR reflects their predefined fragment assembly mechanisms, which cannot introduce new fragments into subsequent searches. This restriction increases their dependence on the initial fragment library and reference ligands used for fragment selection. 

\begin{table}[t]
\centering

\label{tab:fragment_analysis}
\begin{tabular}{lccc}
\toprule
Method & CSR & Soft CSR & NFIR \\
\midrule
AIxFuse & 100.0\% & 100\% & 0.0\% \\
CombiMOTS & 100.0\% & 100\% & 0.0\% \\
FragMCTS & 87.6\% & 100\% & 94.1\% \\
\bottomrule
\end{tabular}
\caption{Analysis of fragment constraint satisfaction and new-fragment introduction.}
\end{table}

\subsection{Ablation Study}

\begin{table}[t]
  
  \label{ablation}
  \begin{center}
    
        \begin{tabular}{lcccr}
          \toprule
          Methods  & DT+MP& MP \\
          \midrule
          
          DeepSeek-V3& 0.0059 & 0.5472\\
          DeepSeek-R1& 0.0062  &0.5547 \\
          ChatGPT & 0.0064 & 0.5530  \\
          
          FragMCTS-DT   &0.1281 & 0.4779 \\

          FragMCTS(DeepSeek-V3)   &0.2468 & 0.8023 \\
          FragMCTS(DeepSeek-R1)& 0.2400  &0.8041 \\
          FragMCTS(ChatGPT) &  0.2412   & 0.7987 \\
          FragMCTS(Fixed library)&  0.0964   & 0.4971 \\
          FragMCTS(Leaf-only Expansion)&  0.1472   & 0.7039 \\
          
          \bottomrule
        \end{tabular}
     
  \end{center}
\caption{Result of ablation studies.}
\end{table}
We conduct ablation studies on the GSK3$\beta$-JNK3 pair benchmark to evaluate the contribution of each module. HV is reported under two settings: the dual-target with multi-property objective setting (DT+MP) and the multi-property-only setting (MP), as shown in Table~\ref{ablation}.
To validate the necessity of PMCTS, we conducted an experiment using the LLM (DeepSeek-V3, DeepSeek-R1 and ChatGPT) to generate molecules independently, without PMCTS-directed tree exploration. The results reveal that the generated molecules achieve low HV of target-specific objectives while achieving high HV of general chemical properties. This observation confirms that LLMs, having been trained on extensive chemical databases, possess a strong inherent bias toward the drug-like chemical space, which also justifies the rationale for employing LLMs as chemical space samplers.
We further evaluate FragMCTS-DT, which uses only dual-target objectives during generation and is then evaluated under the full DT+MP setting. Compared with LLM-only generation, FragMCTS-DT achieves a clear improvement in target-related metric, demonstrating the importance of target-specific objective guidance. Meanwhile, although FragMCTS-DT does not explicitly optimize general pharmacological properties, it still maintains reasonable MP performance, suggesting that the LLM provides useful drug-like chemical priors during molecular sampling.
We also conducted a comparative analysis by substituting the LLM in FragMCTS with DeepSeek-v3, DeepSeek-r1, and ChatGPT. The result demonstrates that the choice of LLMs does not significantly impact the overall performance, demonstrating high robustness. Replacing the dynamic fragment library with a fixed library and restricting expansion to leaf nodes also degrades performance, which highlights the importance of both dynamic fragment feedback and path-wise expansion.

\subsection{Case Study}
\begin{figure}
    \centering
    \includegraphics[width=1.0\linewidth]{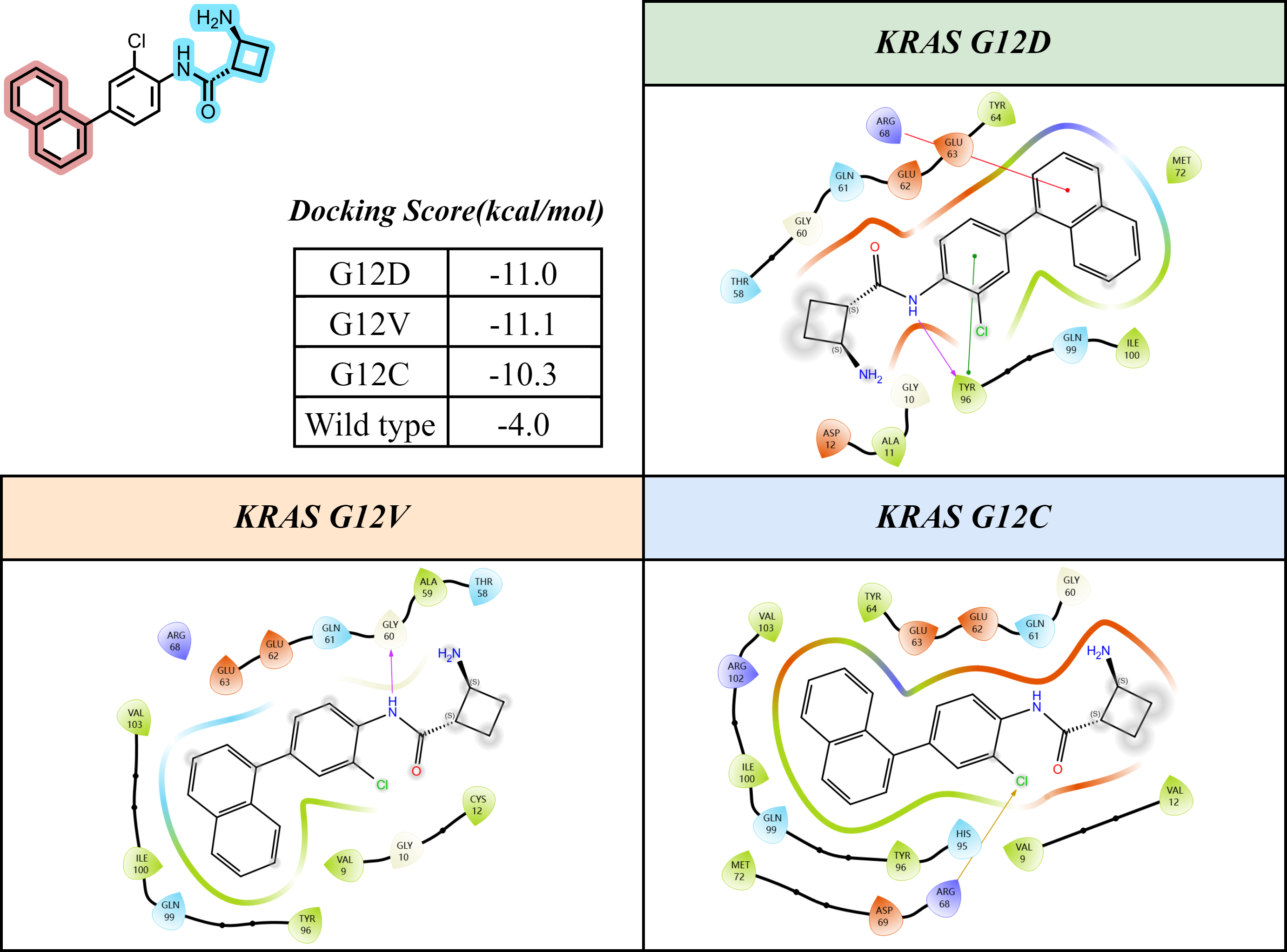}
    \caption{Case study of a generated multi-mutant KRAS inhibitor interacting with targets. The fragment constraints used during generation are highlighted. }
    \label{Case}
\end{figure}
To further evaluate FragMCTS in a practical drug design scenario beyond standard benchmarks, we conduct a case study on KRAS mutant-selective molecule generation. KRAS plays essential roles in normal cellular signaling, whereas its oncogenic mutants are key drivers of human cancers. Therefore, an important design objective is to inhibit disease-associated KRAS mutants while avoiding strong binding to wild-type KRAS.
We select three prevalent KRAS mutants, G12D, G12V, and G12C, as target proteins, and use wild-type KRAS as a de-targeting protein to guide generation. As shown in Figure~\ref{Case}, the generated molecule achieves strong predicted binding affinities toward the three KRAS mutants, while exhibiting much weaker affinity to wild-type KRAS, indicating favorable mutant selectivity.
The interaction analysis further shows that the generated molecule preserves the constrained fragments that contribute to mutant binding. More importantly, the LLM does not simply concatenate the input fragments; it introduces an additional scaffold between them. This newly generated fragment also forms interactions with mutant KRAS pockets, improving the binding complementarity of the molecule. After evaluation, such newly introduced structural motifs can be decomposed and added back to the fragment library, providing high-potential fragments for subsequent exploration. These results demonstrate that FragMCTS can perform goal-directed sampling in fragment-constrained subspaces while progressively expanding the fragment space with potential novel motifs.

\section{Conclusion}
We proposed FragMCTS, a fragment-based framework for multi-objective molecule generation. By coupling Pareto-aware Monte Carlo Tree Search with LLM-based molecular sampling, FragMCTS enables goal-directed molecular sampling within fragment-constrained chemical subspaces. Through extensive evaluations, FragMCTS demonstrates strong performance compared to existing baselines and provides interpretable fragment-level guidance for molecular design. Despite these advances, the goal-directed capability of FragMCTS mainly comes from external heuristic feedback rather than the LLM itself. Future work will explore how to enhance the task-level understanding of LLMs, allowing them to better connect fragment structures with pharmacological objectives and protein–ligand interactions.

\section{Acknowledgements}
This work was supported by the National Natural Science Foundation of China under Grant U22A2098, and Grant 62676166; the Key Science and Technology Development Plan of Jilin Province under Grant No.20240302078GX; and the Scientific and Technological Innovation Project of Changbaishan Laboratory, Jilin Province under Grant No. CBS2026006-04.
\bibliography{aaai2027}


\clearpage
\appendix

\twocolumn[{
    \centering
    \Large\bfseries Appendix
    \par\vspace{1.5em}
}]

\section{Implementation details}
\subsection{Pseudocode of FragMCTS}

Algorithm~\ref{alg:fragmcts} summarizes the overall workflow of FragMCTS. The detailed definitions of node-level Pareto-UCB, fragment-level Pareto-UCB, LLM-based feasibility filtering, and reward backpropagation are provided in the main text.

\begin{algorithm}
\caption{FragMCTS}
\label{alg:fragmcts}
\begin{algorithmic}[1]
\STATE \textbf{Input:} Initial molecular pool $\mathcal{D}_{0}$; number of iterations $T$; objective oracles $\{f_j\}_{j=1}^{M}$;
\STATE \textbf{Output:} Generated molecule set $\mathcal{D}^{(T)}$

\STATE Evaluate molecules in $\mathcal{D}^{(0)}$ using objective oracles
\STATE Decompose molecules in $\mathcal{D}^{(0)}$ by BRICS to construct the initial fragment library $\mathcal{F}^{(0)}$
\STATE Initialize the root node $s_0$ with $\mathcal{C}(s_0)=\emptyset$
\STATE Initialize node archives and visit counts using $\mathcal{D}^{(0)}$

\FOR{$t=1$ to $T$}

    \STATE \textbf{Selection}
    \STATE Select a path $\mathcal{P}=(s_0,s_1,\ldots,s_L)$ from the root using \textbf{Node-level UCB}

    \STATE \textbf{Path-Wise Expansion}
    \STATE Initialize the set of newly created nodes $\mathcal{S}_{new}\leftarrow\emptyset$
    \FOR{each node $s_i \in \mathcal{P}$}
        \STATE Select candidate fragments $\mathcal{G}^{(t)}(s_i)$ from $\mathcal{F}^{(t)}$ using \textbf{Fragment-level UCB}
        \STATE Filter candidate fragments by LLM.

        \FOR{each fragment $F \in \mathcal{G}^{(t)}_{\mathrm{filtered}}(s_i)$}
            \STATE Create a child node $s'$ with $\mathcal{C}(s')=\mathcal{C}(s_i)\cup\{F\}$
            \STATE Add $s'$ to the search tree and $\mathcal{S}_{new}$
        \ENDFOR
    \ENDFOR

    \STATE \textbf{Simulation}
    \STATE Initialize the newly generated molecule set $\mathcal{D}_{new}^{(t)}\leftarrow\emptyset$
    \FOR{each newly created node $s' \in \mathcal{S}_{new}$}
        \STATE Generate molecules conditioned on $\mathcal{C}(s')$
        \STATE Add valid generated molecules to $\mathcal{D}_{new}^{(t)}$
    \ENDFOR

    \STATE \textbf{Backpropagation}
    \FOR{each molecule $m \in \mathcal{D}_{new}^{(t)}$}
        \STATE Evaluate $m$ with oracles to obtain its reward vector
        \STATE Update the archives and visit counts of nodes on the generation path of $m$
        \STATE Decompose $m$ by BRICS.
    \ENDFOR

    \STATE Update the generated molecule set

    \STATE Update the fragment library

\ENDFOR

\RETURN $\mathcal{D}^{(T)}$

\end{algorithmic}
\end{algorithm}
\FloatBarrier
\subsection{Computing Resource.} The experiments were done using an Intel(R) Xeon(R) CPU E5-2673 v4 @ 2.30GHz. For the LLM component, we rely on API based access provided by the service provider, which requires no local computational resources.
\subsection{Hyperparameters}

\subsubsection{Molecule Docking.} We use smina~\cite{smina} to compute the affinity between the compounds and the target protein. Docking was conducted in a ligand-based localization mode, where the docking box was centered on the position of the reference ligand in the corresponding protein--ligand complex. The box size was uniformly set to \(10 \times 10 \times 10~\text{\AA}^3\) across all targets to ensure consistent evaluation settings. Target structures and binding center coordinates are curated through the Protein Data Bank (PDB), and ligand preparation is made with Maestro. The PDB IDs of target proteins are: GSK3$\beta$ (6Y9S), JNK3 (4WHZ), ROR$\gamma$t (5NTP), DHODH (6QU7), KRAS-wild-type (6MBT), KRAS-G12D (7RPZ), KRAS-G12V (8AZZ), KRAS-G12C (6OIM).
\subsubsection{Normalization.} To normalize all objective functions into the range of $[0, 1]$ and reformulate the multi-attribute optimization as a consistent maximization problem, we employ Gaussian normalization following ~\cite{PMMG}.
For the objectives to be maximized, we use the max gaussian function:
\begin{equation}
        Normal(x|\mu,\sigma)=
        \begin{cases}
          1   &  \text{if $x\geq\mu$} \\
          \frac{1}{\sqrt{2\pi\sigma}}exp(-\frac{(x-\mu)^2}{2\sigma^2})
           &  \text{if $x < \mu $}
        \end{cases}   
\end{equation}
For the objectives to be minimal, we use the min gaussian function:
\begin{equation}
        Normal(x|\mu,\sigma)=
        \begin{cases}
          1   &  \text{if $x\leq\mu$} \\
          \frac{1}{\sqrt{2\pi\sigma}}exp(-\frac{(x-\mu)^2}{2\sigma^2})
           &  \text{if $x > \mu $}
        \end{cases}   
\end{equation}
\subsubsection{}  
\begin{figure*}[h]
    \centering
    \includegraphics[width=1.0\linewidth]{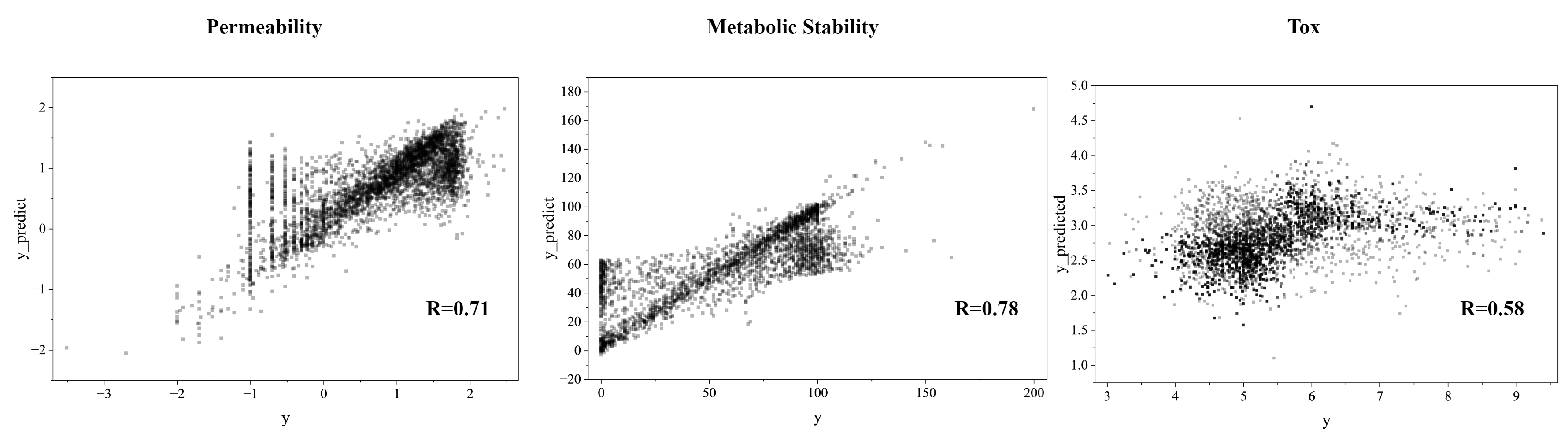}
    \caption{Correlation plots of the predicted objective values for 
test data and corresponding experimental values.}
    \label{relative}
\end{figure*}

Following the aforementioned settings\cite{PMMG,properties}, the Light Gradient Boosting Machine (LightGBM) was employed to predict the permeability, metabolic stability, and toxicity properties. The model takes Morgan fingerprints as input features. For performance evaluation, the model was trained on datasets retrieved from ChEMBL and the Therapeutics Data Commons (TDC). As illustrated in Figure \ref{relative}, the high Spearman correlation coefficients between the predicted values and ground truth labels demonstrate the model's robust predictive capacity for these three attributes, confirming its suitability as an objective function for molecule optimization.
\subsection{Prompt for LLMs}
\begin{figure*}[h]
    \centering
    \includegraphics[width=0.8\linewidth]{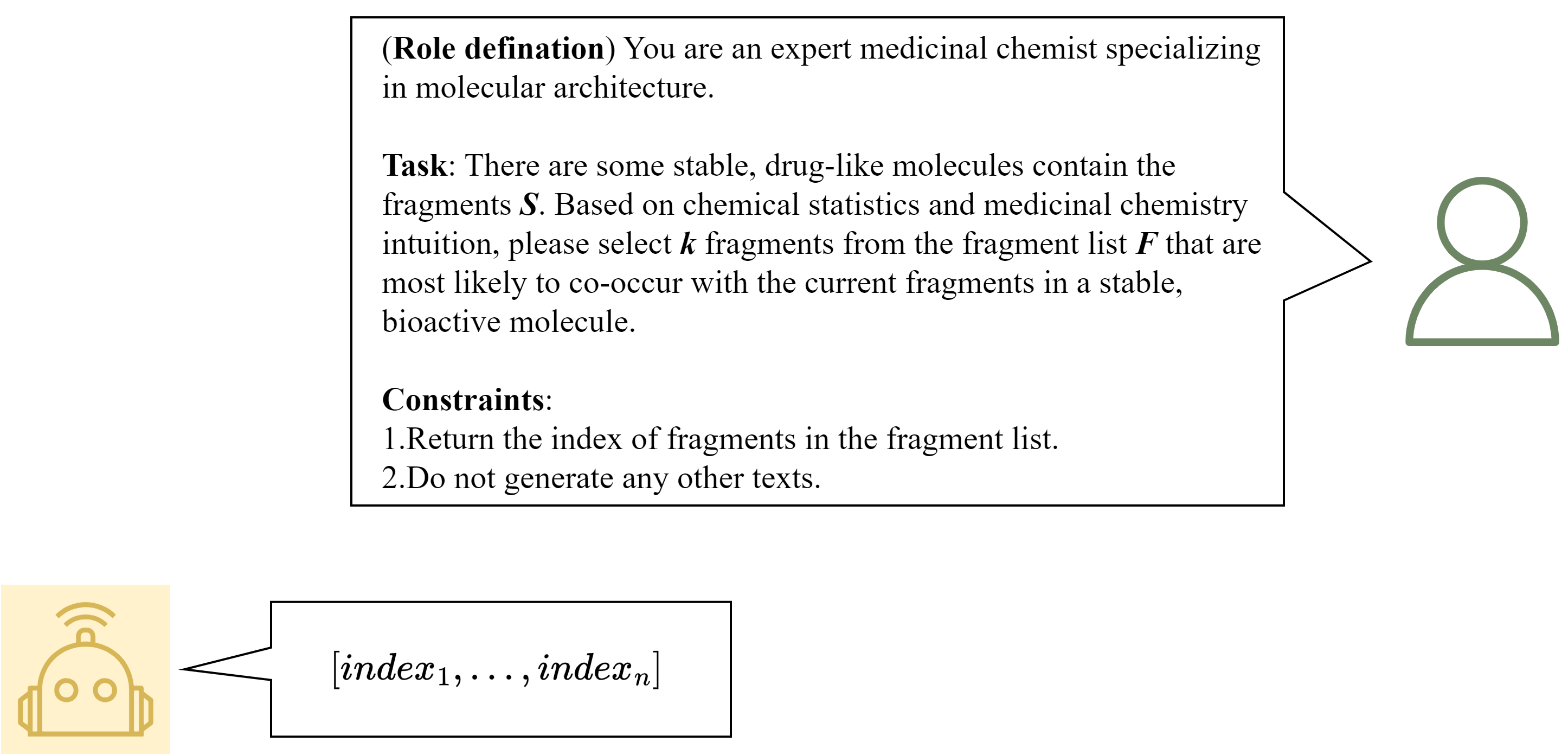}
    \caption{Prompt for explanation.}
    \label{prompt expension}
\end{figure*}
\begin{figure*}[h]
    \centering
    \includegraphics[width=0.8\linewidth]{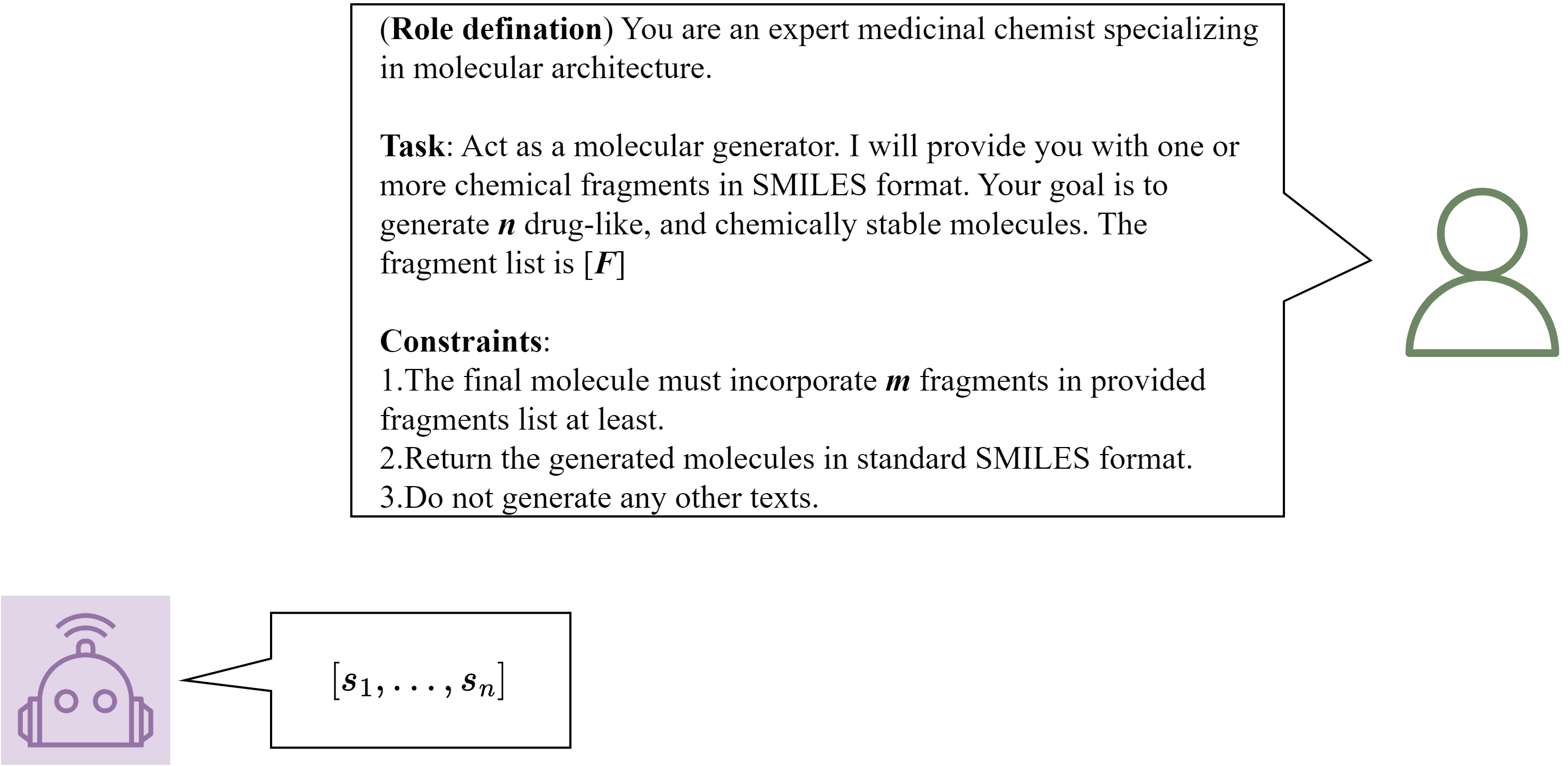}
    \caption{Prompt for simulation.}
    \label{prompt generation}
\end{figure*}

We define the LLM as an expert medicinal chemist specializing in molecular architecture. To enable informed fragment selection based on the current state, the LLM is prompted to output specific indices from a provided fragment candidate list, thereby facilitating a structured explanation of its decision-making process, as illustrated in Figure \ref{prompt expension}. To enable the LLM to sample molecules within the defined chemical subspace, we provide the current node state as context, allowing for adaptive and autonomous molecule generation, as illustrated in Figure \ref{prompt generation}.

\section{Additional Experiment}
\subsection{Analysis of Runtime, Molecular Validity, and Uniqueness}
As shown in Table~\ref{runtime}, FragMCTS achieves high validity, the highest uniqueness, and the shortest runtime among the compared methods. During inference, LLM API latency is the primary runtime bottleneck.
\begin{table}[t]
  \caption{Runtime.}
  \label{runtime}
  \begin{center}
    
        \begin{tabular}{lccccr}
          \toprule
          Methods  & Valid& Unique&Runtime \\
          \midrule
          
          PMMG&92.71\% & 82.75\%&179h\\
          CombiMOTS& 100\%  &95.41\%&102h \\
          AIxFuse & 100\%& 92.34\%&125h  \\
          
          FragMCTS   &95.47\% & \textbf{97.52}\%&\textbf{77h} \\

          \bottomrule
        \end{tabular}
     
  \end{center}

\end{table}
\subsection{Different thresholds of CSR}
\begin{table}[t]
  \caption{Different thresholds of CSR}
  \label{CSR}
  \begin{center}
    
        \begin{tabular}{lccr}
          \toprule
          Threshold  & CSR\\
          \midrule
          
          50\%&100\%\\
          60\%& 99.1\% \\
          70\%& 97.6\%  \\
          
          80\%&94.9\%\\
          90\%&91.5\%\\
          100\%&87.6\%\\

          \bottomrule
        \end{tabular}
     
  \end{center}

\end{table}
Table~\ref{CSR} indicates that most generated molecules preserve the constraint fragments. Analysis of molecules that violate the fragment constraints showed that deviations involved positional changes, additions, or deletions of carbon atoms in acyclic chains, while ring structures remained intact. These results support that these deviations have a limited impact on the properties.
\subsection{Evaluation with different function}
o assess potential oracle overfitting, we reevaluated the generated molecules using ADMETlab and the Vinardo scoring function, neither used during optimization. As shown in Table~\ref{Evaluation} FragMCTS maintains the best performance, providing evidence that its gains generalize beyond the optimization oracles.
\begin{table}[t]
  \caption{Evaluation results.}
  \label{Evaluation}
  \begin{center}
    
        \begin{tabular}{lcccr}
          \toprule
          Methods  & HV& R2 \\
          
          \midrule
          Reinvent & 0.0749 $\pm$ 0.0089 & 0.8534$\pm$0.0082  \\
          PMMG& 0.0092$\pm$0.0041 & 0.9894$\pm$0.0114\\
          CombiMOTS& 0.0821$\pm$0.0039 & 0.9549$\pm$0.0068 \\

          FragMCTS   & \textbf{0.2517$\pm$0.0062} & \textbf{1.2869$\pm$0.0081}\\

          \bottomrule
        \end{tabular}
     
  \end{center}

\end{table}
\subsection{Property Distribution and Trade-Off Analysis}
\begin{figure*}
    \centering
    \includegraphics[width=0.8\linewidth]{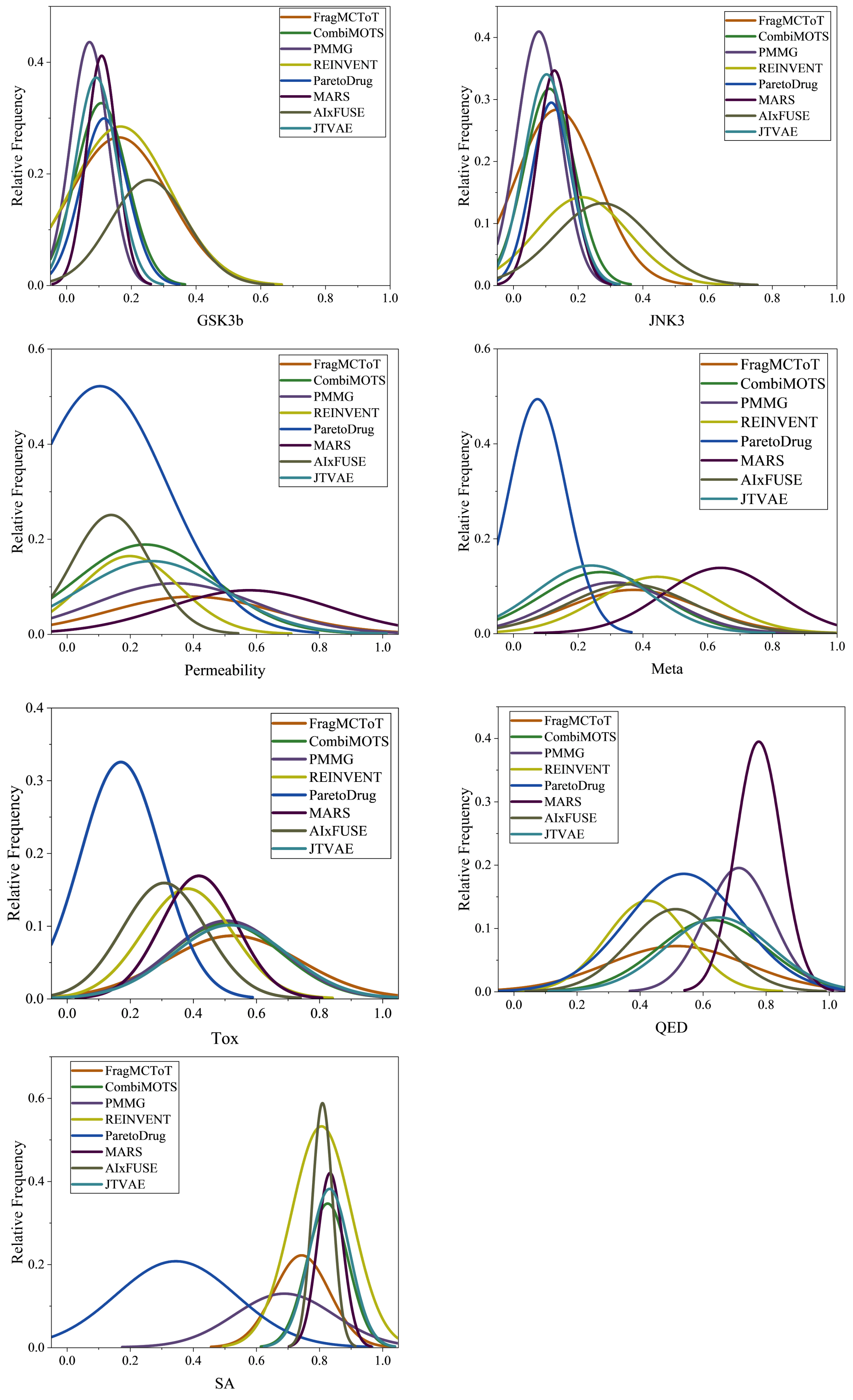}
    \caption{Normalized distributions of the generated molecules in dual-target multi-objective task targeting GSK3$\beta$-JNK3.}
    \label{Dis GSK}
\end{figure*}

\begin{figure*}
    \centering
    \includegraphics[width=0.8\linewidth]{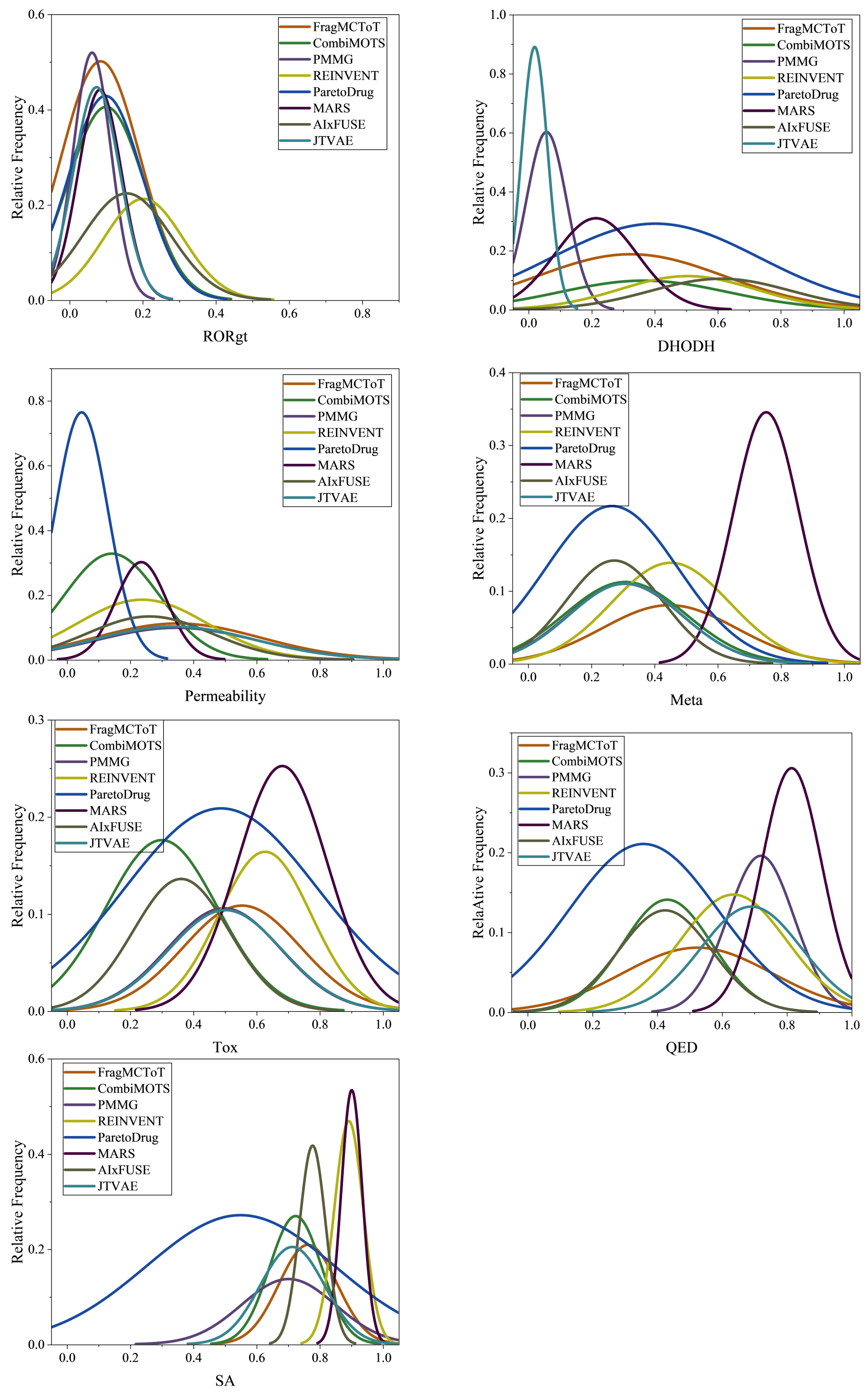}
    \caption{Normalized distributions of the generated molecules in dual-target multi-objective task targeting DHODH-ROR$\gamma$t.}
    \label{Dis DHODH}
\end{figure*}

Figures \ref{Dis GSK} and \ref{Dis DHODH} illustrate the property distributions of molecules generated under dual-target and multi-attribute constraints. Notably, while FragMCToT does not consistently achieve the optimum across every individual property, it excels in navigating the trade-offs between competing objectives, thereby yielding the highest Hypervolume (HV). Furthermore, the concentration of all attributes within the high-drug-likeness range underscores the framework's significant potential for practical drug discovery applications.
\label{distribution}

\subsection{Analysis of Chemical Space Exploration}
\subsubsection{Dynamic Search Trajectory in Chemical Space}
\begin{figure*}
    \centering
    \includegraphics[width=1\linewidth]{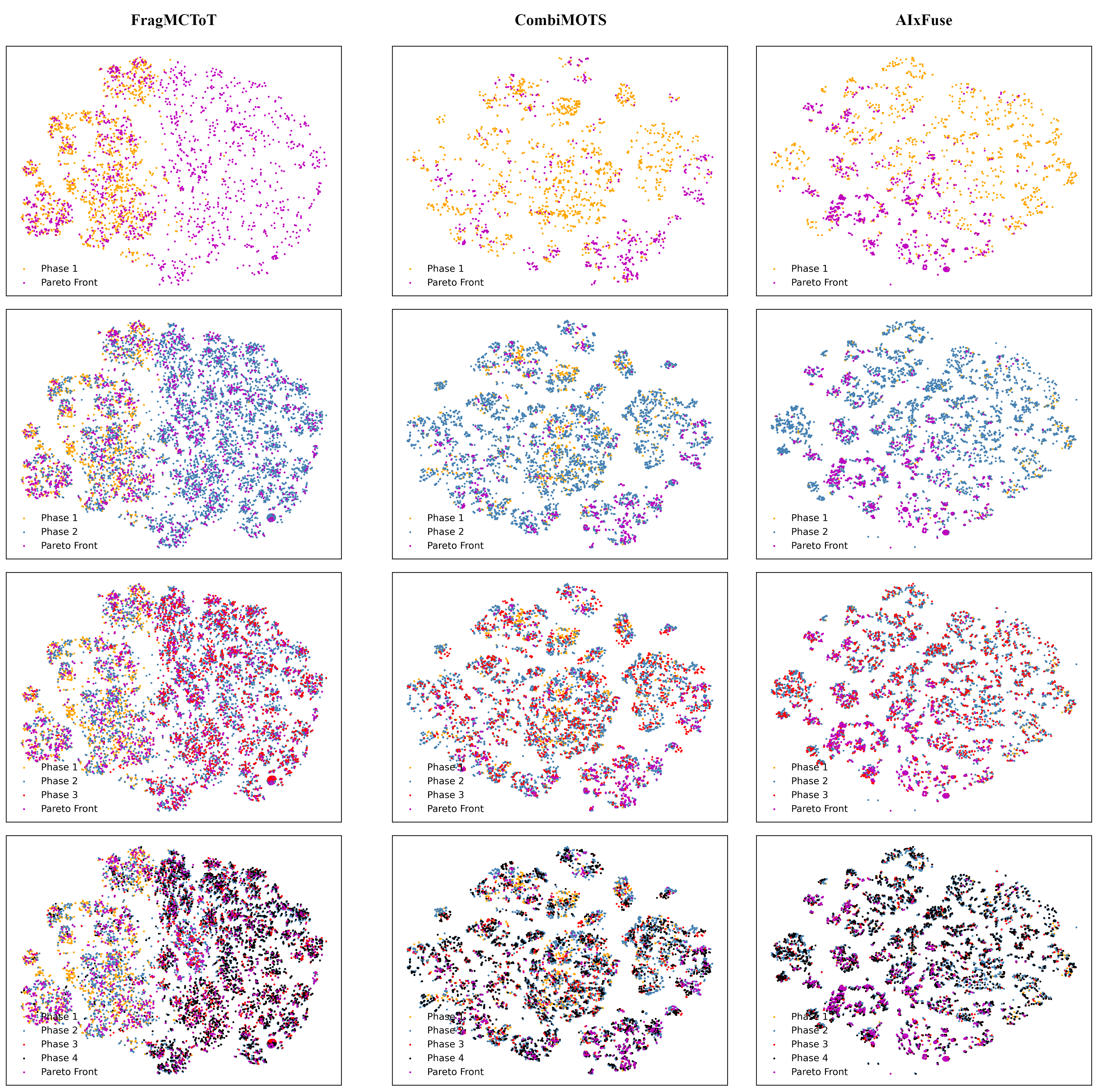}
    \caption{TSNE analysis in different phases targeting DHODH-ROR$\gamma$t.}
    \label{DHODH TSNE}
\end{figure*}

\begin{figure*}
    \centering
    \includegraphics[width=1\linewidth]{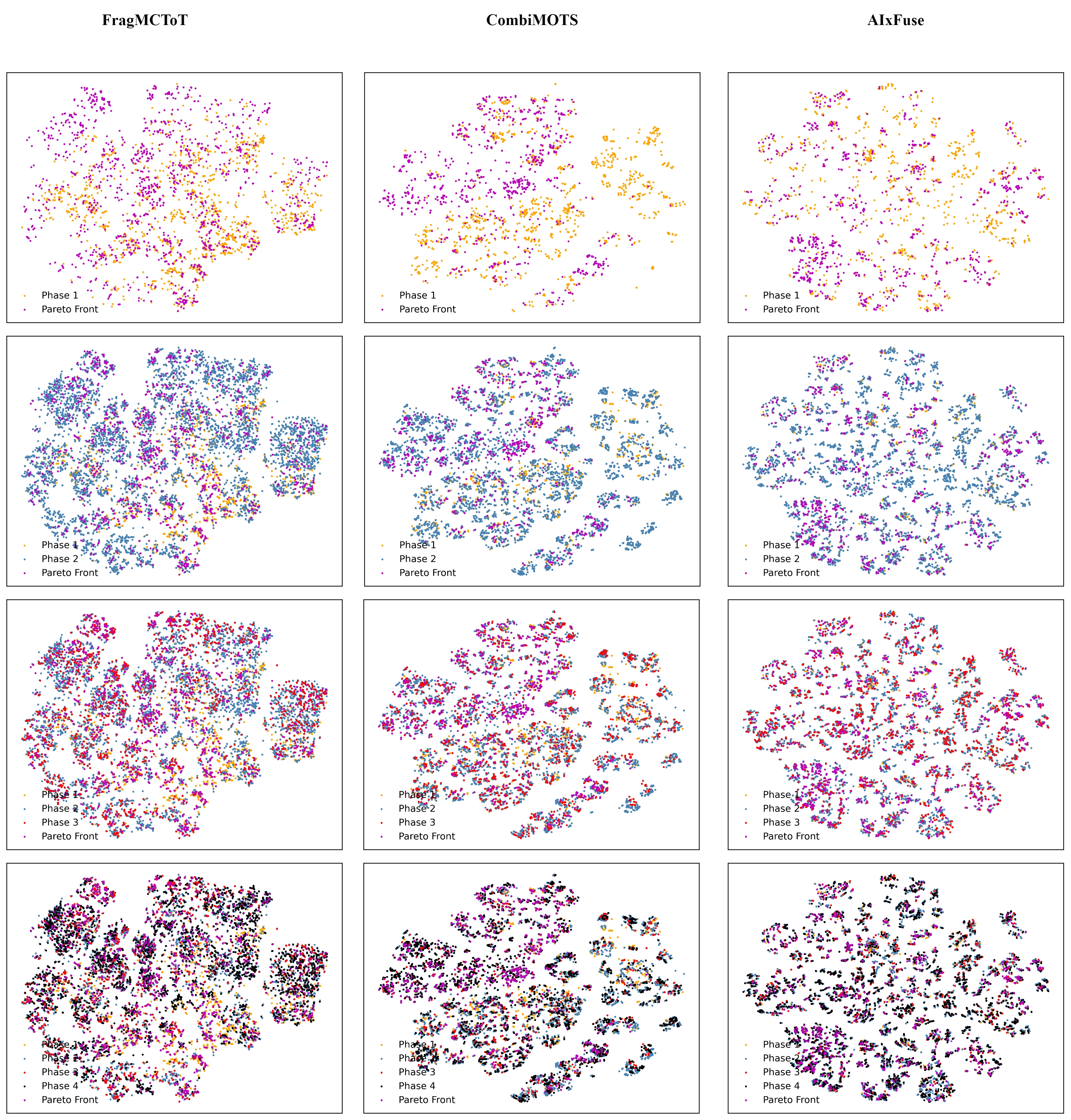}
    \caption{TSNE analysis in different phases targeting GSK3$\beta$-JNK3.}
    \label{GSK TSNE}
\end{figure*}

To investigate the evolutionary trajectory of our model, we visualize the generated molecules across four sequential stages: the first 2000, 2000–4000, 4000–6000, and 6000–10000 molecules alongside the final Pareto front. By applying t-SNE dimensionality reduction to the molecule fingerprints (Figures \ref{DHODH TSNE} and \ref{GSK TSNE}), we observe the search dynamics of different frameworks.

Notably, FragMCToT exhibits a clear and progressive expansion into vast, previously uncharted chemical regions, demonstrating its powerful exploration capability. In contrast, baselines like CombiMOTS and AIxFuse tend to cluster within localized, known regions, failing to push the boundaries of the objective space. This visual evidence underscores the effectiveness of our PMCTS-guided heuristic in breaking out of local optima to discover novel chemical scaffolds.
\subsubsection{Structural Novelty Relative to the Initial Library}
\begin{figure*}[t]

    \includegraphics[width=1\linewidth]{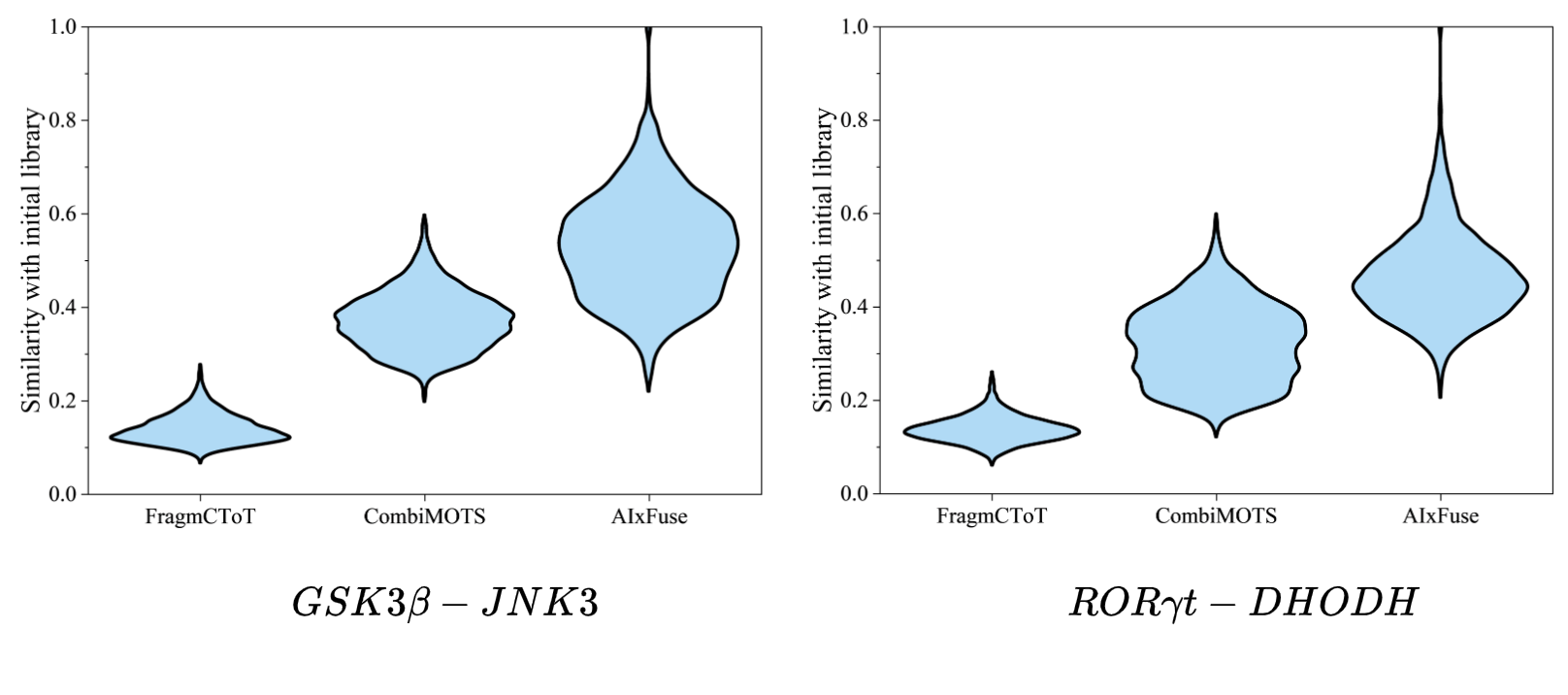}
    \caption{Structural similarity between generated molecules and the initial library. A lower similarity indicates that the search process is less constrained by the reference library, demonstrating superior exploration capability in uncharted chemical space. }
    \label{Sim_with_init}
\end{figure*}
To validate the exploration capability of our model, we computed the structural similarity between the generated molecules and the initial library (Figure \ref{Sim_with_init}). The results indicate that our method can effectively navigate into novel regions, whereas baseline methods remain confined within the chemical space defined by the initial library. A more intuitive t-SNE analysis in Appendix \ref{distribution} illustrates the dynamic search trajectory of FragMCToT: it initially traverses uncharted regions of the chemical space to ensure broad exploration, before progressively converging onto the vicinity of the Pareto frontier. This behavior underscores a robust balance between global exploration and local exploitation. By performing objective-directed exploration of novel chemical spaces, our method can identify high-affinity candidates without the need for active inhibitors as references, which is suitable for the challenges of drug design against novel or understudied targets.
\end{document}